\documentclass{article}
\usepackage{arxiv}

\usepackage[utf8]{inputenc} 
\usepackage[T1]{fontenc}    
\usepackage{hyperref}       
\usepackage{url}            
\usepackage{booktabs}       
\usepackage{amsfonts}       
\usepackage{nicefrac}       
\usepackage{microtype}      
\usepackage{lipsum}		
\usepackage{graphicx}
\usepackage[numbers]{natbib}
\usepackage{doi}
\usepackage{amsmath}
\usepackage{subfig}
\usepackage{float}
\usepackage{multirow}
\usepackage{tikz}
\usepackage{tabularray}

\usetikzlibrary{arrows.meta, positioning, calc}

\title{RePDepth: Redesigning Lightweight Monocular Depth Estimation Beyond Straightforward Scaling}

\author{ 
    \href{https://orcid.org/0000-0002-9248-6858}{\includegraphics[scale=0.06]{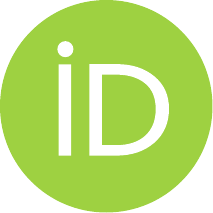}\hspace{1mm}Kai Yin\textsuperscript{1}\thanks{Corresponding author: kai.yin@auckland.ac.nz.}} \quad
    \href{https://orcid.org/0000-0001-8094-5343}{\includegraphics[scale=0.06]{orcid.pdf}\hspace{1mm}Morteza Biglari-Abhari\textsuperscript{1}} \vspace{2mm} \quad
    \href{https://orcid.org/0000-0003-1543-5931}{\includegraphics[scale=0.06]{orcid.pdf}\hspace{1mm}Seyed Reza Shahamiri}\textsuperscript{1, 2} \quad
    \href{https://orcid.org/0000-0002-0523-7379}{\includegraphics[scale=0.06]{orcid.pdf}\hspace{1mm}Maryam Hemmati}\textsuperscript{1} \vspace{4mm}\\
    \textsuperscript{1}Department of Electrical, Computer and Software Engineering, \\
    University of Auckland, Auckland, New Zealand \\
    \texttt{\{kai.yin, m.abhari, reza.shahamiri, m.hemmati\}@auckland.ac.nz} \vspace{2mm}\\
    \textsuperscript{2}DeepNet Discovery Network, The University of Auckland, New Zealand \\
    Auckland, New Zealand \\
    \texttt{admin@rezanet.com}
}

\renewcommand{\undertitle}{}
\renewcommand{\headeright}{}

\hypersetup{
pdftitle={RePDepth: Redesigning Lightweight Monocular Depth Estimation Beyond Straightforward Scaling},
pdfauthor={Kai Yin, Morteza Biglari-Abhari, Seyed Reza Shahamiri, Maryam Hemmati},
pdfkeywords={Computer Vision, Monocular Depth Estimation, Lightweight Neural Networks, Hybrid Vision Transformers},
pdfsubject={cs.AI}
}

\date{}
\begin{document}
\maketitle

\begin{abstract}
Monocular Depth Estimation (MDE) plays a vital role in enabling intelligent systems to perceive 3D structures from a single image. 
However, while high-performing frameworks rely on computationally heavy Vision Transformer (ViT) encoders, the performance of existing lightweight models still lag behind.
To bridge this gap, we introduce a lightweight model named Representation-Preserving Depth (RePDepth), demonstrating a viable pathway to adapt the Large Foundation Model (LFM) architecture for lightweight architectures with minimal performance degradation.
RePDepth is built upon the encoder-DPT decoder architecture, leveraging a ViT-CNN hybrid encoder named MobileViT to simultaneously achieve global receptive fields and high inference efficiency.  
Crucially, revealing that conventional Multi-scale Skip Connections (MSC) are sub-optimal in multiple lightweight settings, we adopt Deep-shifted Skip Connections (DSC) to route features with larger receptive fields.
To adapt bin-centric paradigms to resource-constrained architectures, we further design a lightweight metric depth head, HieR module, based on a bin-centric approach with coarse-to-fine refinement.
In-domain evaluations demonstrate that RePDepth outperforms existing lightweight MDE methods, achieving competitive accuracy with a marginal 3\% performance drop on the KITTI dataset compared to LFMs, while significantly reduce the model size by around 200 times (with minimum of 1.85M parameters).
Finally, extensive experiments provide deeper insights into the widely observed indoor-outdoor performance gap, validate our model's robust zero-shot metric depth estimation across diverse datasets, and highlight its edge deployment capabilities. The is available at \url{https://github.com/Kai-Yin-UoA/RePDepth}.
\end{abstract}


\section{Introduction}
\label{sec:intro}

Monocular Depth Estimation (MDE) provides spatial understanding for intelligent systems using minimal sensors, benefiting applications in autonomous driving, VR/AR, robotics, etc. Recently, large foundation MDE models have significantly improved the performance of monocular depth estimation. However, these performance gains come at the cost of substantially increased model size and computational complexity, which hinders the practical deployment of MDE in real-world scenarios.
In contrast, customized lightweight MDE models have weak encoders that suffer from limited feature representation capabilities, resulting in a substantial in-domain performance gap compared with Large Foundation Model (LFM).

In the domain of MDE, Eigen \cite{eigen2014depth} pioneered a deep learning-based MDE model based on Convolutional Neural Network (CNN). Then, a series of developments \cite{godard2017monodepthv1,cao2017estimating,fu2018dorn,godard2019monodepthv2,bhat2022localbins, li2024binsformer} have been published to further improve the overall performance of MDE. DPT \cite{ranftl2021dpt} published an early work to utilize a Vision Transformer (ViT) \cite{dosovitskiy2020image} as the encoder for feature extraction. To date, foundation MDE models \cite{bhat2023zoedepth,yang2024da1,yang2024da2,lin2025da3} primarily rely on ViT-based encoders paired with DPT decoders to achieve state-of-the-art performance. However, this design not only increases parameters but also reduces inference speed. 
To enable practical deployment, related research explores lightweight monocular depth estimation that balances efficiency and accuracy. 
Early pioneering work, such as FastDepth \cite{wofk2019fastdepth}, significantly reduced model complexity by utilizing MobileNetV1 \cite{howard2017mobilenets} combined with network pruning.
Subsequent efforts have continued to explore efficient backbone alternatives, with models leveraging DDRNet-23-slim \cite{rudolph2022guidedepth} or, more recently, coupling MobileNetV2 with a Vision Mamba (VMamba) decoder in LMDepth \cite{long2025lmdepth}.
Taken together, the encoder plays a critical role in determining the performance of monocular depth estimation (MDE) models \cite{bhat2023zoedepth, yang2024da1, yang2024da2}. 
However, existing lightweight MDE methods commonly rely on manually designed compact encoders whose limited representation capacity constrains depth estimation accuracy. 
For instance, TST \cite{lee2023tst} attempted to integrate ViT modules into lightweight MDE, employing multi-scale skip connections with Multi-Head Attention to share global tokens with the decoder. 
This manually designed encoder prevents features from deeper encoder layers from benefiting from the global representations provided by the ViT blocks.
Moreover, current research also predominantly employ Multi-scale Skip Connections (MSC), assuming that shallow encoder features provide essential geometric details. 
In lightweight encoders, however, shallow features are less robust than those learned by large-scale ViTs and may propagate local noise rather than meaningful geometric context. 
Finally, the metric depth prediction head also needs to be specifically designed to preserve accurate depth representations under limited parameter and computational constraints.

\begin{figure}[t!]
    \centering
        \includegraphics[width=0.5\linewidth]{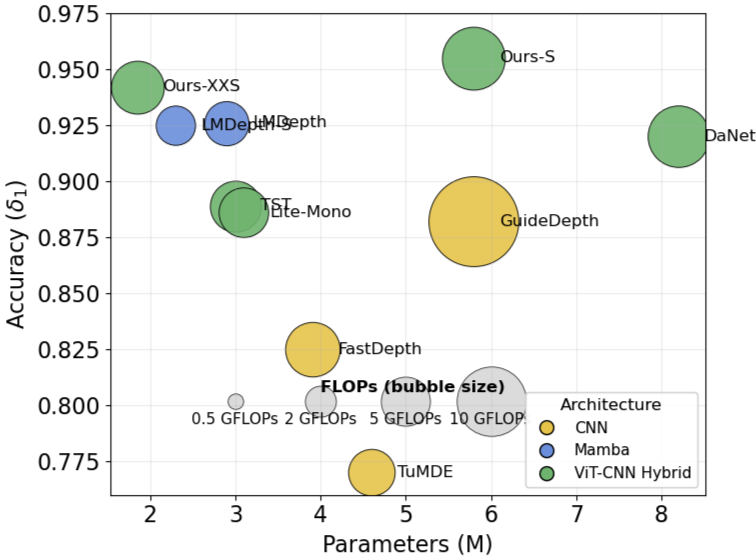}

    \caption{ Comparison of performance, parameter size, and computational cost. The results are based on the outdoor dataset KITTI \cite{geiger2013kitti} with input size of 384×1152. RePDepth-S and RePDepth-XXS achieve the highest $\delta_1$ with relatively small model size at a similar computational budget. Notably, with a mere 1.86M parameters, our model achieves 94.2\% $\delta_1$, surpassing the previous SOTA by over 2\%. Remarkably, this performance trails large foundation models (e.g., Depth Anything V1 and V2 \cite{yang2024da1, yang2024da2}) by only $\sim4\%$. RePDepth-S achieves a $\delta_1$ accuracy of 95.5\%, trailing large foundation models (e.g., Depth Anything V1 and V2) by only $\sim4\%$.
    }
    \label{fig:trade_off}
\end{figure}

To address these issues, we introduce a lightweight Representation-Preserving Depth (RePDepth) model built on an encoder-DPT decoder architecture. 
The design of RePDepth is motivated by our observation that direct pruning of foundation models based on encoder-DPT decoder framework leads to significant performance degradation, proving straightforward scaling (reduce embedding dimension, depth, and number of heads) to be inviable for lightweight MDE. We instead seek a backbone that is inherently lightweight while retaining global context modeling. Accordingly, we adopt MobileViT \cite{mehta2021mobilevit}, a compact CNN–ViT hybrid that achieves a more favorable accuracy–efficiency trade-off than pruned DINOv2 \cite{oquab2023dinov2} and MobileNet variants \cite{sandler2018mobilenetv2,howard2019searching}. To fully exploit the global representations learned by MobileViT, we further introduce Deep-Shifted Skip Connections (DSC), which propagate features from deeper encoder stages to the decoder. We further find that DSC consistently outperforms conventional multi-scale skip connections across multiple encoders in multiple existing models.
Moreover, we introduce Hierarchy Regression (HieR), a lightweight metric depth head that combines exponentially spaced bin anchors with adaptive adjustment and residual-based fine-grained refinement.
Finally, RePDepth achieves a lightweight size of 1.85M and 5.86M, a strong in-domain accuracy, robust zero-shot generalization, and low-latency edge deployment, while providing key insights into how dataset camera view bias drives the indoor-outdoor performance gap. The comparison of performance, parameter size, and computational cost is shown in Figure \ref{fig:trade_off}.
Our contributions can be summarized as follows:
\begin{itemize}
    \item We demonstrate that adapting the Encoder-DPT decoder framework yields a viable path for lightweight MDE superior performance when paired with thoughtfully tailored compact components. Besides, naively compressing large vision encoders fails to deliver optimal performance in our case.
    \item We present the rationale behind our encoder selection and accordingly select MobileViT, a lightweight hybrid CNN–ViT backbone that achieves most of the parameter reduction while largely preserving depth estimation accuracy.
    \item We reveal that shallow features in multi-scale skip connections of lightweight encoders are not an optimal design. To solve this, we adopt deep-shifted skip connections to preserve global context.
    \item We introduce a lightweight metric depth representation head, Hierarchy Regression (HieR) module, enabling fine-grained depth decoding while maintaining minimal computational overhead.
    \item Extensive experiments confirm that RePDepth achieves SOTA in-domain accuracy yielding $\delta_1$ of 94.2\%/95.5\% on KITTI with only 1.85M/5.86M, only $\sim3\%$ performance loss compared with LFMs \cite{yang2024da1, yang2024da2}, and real-time inference on edge devices, accompanied by in-depth analysis of the indoor-outdoor performance gap.
\end{itemize}

\section{Related Works}
\label{sec:related_works}

\subsection{The development of MDE}
Eigen \cite{eigen2014depth} is known as the first attempt to estimate dense depth with deep learning. The following research further investigated more rational CNN structures. For instance, DORN \cite{fu2018dorn} in 2018 was introduced with a new ordinal regression method. This method leverages ResNet \cite {he2016resnet} and spacing-increasing discretization (SID) strategy to transform depth estimation into an ordinal regression problem. With the establishment of ViT \cite{dosovitskiy2020image} in 2021, a new shift in backbone was performed. One of the impressive works is DPT \cite{ranftl2021dpt}. In this study, the encoder was replaced with ViT and kept the CNN decoder, forming a ViT-CNN hybrid architecture. Another attempt called AdaBins \cite{bhat2021adabins} changed the representation of depth to gain dynamic and flexible regression, leading to a new branch of MDE methodology. MiDaS \cite{ranftl2020towards} proposed a training paradigm with mixed five datasets and then also tested on six datasets. ZoeDepth \cite{bhat2023zoedepth} combined relative depth estimation and metric scale into a single framework, tested on 12 datasets in a relative fashion, and then adjusted the model on two datasets with a metric fine-tuning method. Depth Anything \cite{yang2024da1} trained with 62M unlabeled images and then tested on KITTI \cite{geiger2013kitti} and NYUDv2 \cite{Silberman2012nyudv2} dataset. 

\subsection{Light-weight MDE models}

FastDepth \cite{wofk2019fastdepth} introduced an encoder-decoder model optimized for mobile deployment, combining depthwise separable convolutions with real-time inference capability. In this work, they also applied network pruning to remove redundant computational demand and improve inference speed. 
Tu et al. proposed TuMDE \cite{tu2020tumde} using MobileNetv2 and a more simplified decoder than FastDepth. In their study, a reinforcement learning strategy was adopted to automatically prune redundant channels. 
GuideDepth \cite{long2025lmdepth} further improved the performance of lightweight MDE by leveraging guided feature fusion and distillation to preserve structural details under limited computation.
LMDepth \cite{long2025lmdepth} leveraged MobileNetv2 as their encoder and established a vision-mamba-based decoder.
More recently, LMDepth \cite{long2025lmdepth} achieved competitive results by combining MobileNetv2 with VMamba decoder, demonstrating the potential of advanced depth regressors. TST \cite{lee2023tst}, adopted a Token-Sharing Transformer (TST). The TST module is a skip connection between encoder and decoder, incorporating a multi-head attention and a feed-forward network. However, the multi-head attention features produced in the TST module are not shared with other layers within the encoder. 
A closer look at the evolution of MDE reveals that the progress of lightweight approaches is closely tied to advancements in encoder design.
Despite these advances, most lightweight models still face challenges in maintaining high accuracy across large-scale datasets.
Our work follows this line of research by designing a lightweight and high-performing MDE framework that integrates efficient feature extraction, hierarchical regression, and loss-aware depth refinement.




\begin{figure}[t!]
    \centering

        \centering
            \includegraphics[width=\linewidth]{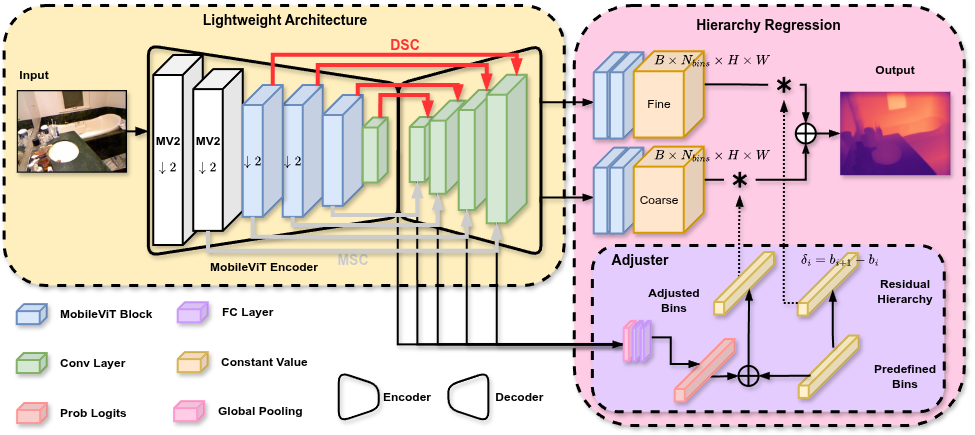}

    \caption{
    Overview of the proposed model. The framework comprises encoder-DPT decoder architecture (yellow shaded area)—pairing a MobileViT encoder with a channel-reduced DPT \cite{ranftl2021dpt} decoder—and a Hierarchy Regression (HieR) module (pink shaded area). 
    } 
     \label{fig:overview}
\vspace{-0.5cm}
\end{figure}


\section{Methodology}
\label{sec:methodology}

\subsection{Light-weight Architecture}
Figure \ref{fig:overview} illustrates the overall architecture of RePDepth. Following the encoder-DPT decoder architecture adopted by recent foundation MDE models \cite{bhat2023zoedepth,yang2024da1,yang2024da2}, RePDepth is designed from the perspective of representation preservation rather than straightforward model compression. Further, we employ a lightweight MobileViT \cite{mehta2021mobilevit} encoder to maintain efficient global representation learning, a channel-reduced DPT decoder for computationally efficient dense prediction, and Deep-shifted Skip Connections to enable deeper-layer features with stronger global context.
Finally, a lightweight metric depth head, Hierarchy Regression (HieR) module, to produce accurate metric depth estimation with minimal computational overhead.

\subsubsection{Lightweight Encoder}
Monocular depth estimation critically requires a global receptive field to capture scene geometry. While traditional CNNs lack long-range dependencies due to local operations, pure ViT encoders incur heavy computational overhead and latency. A ViT-CNN hybrid encoder provides the ideal trade-off, achieving a lightweight footprint while preserving strong representation capacity.

To provide global priors under extreme computational constraints, we regarded encoder $\mathcal{E}$ as a capacity-aware hierarchical feature extractor. Rather than adopting pure CNNs or ViTs, we construct $\mathcal{E}$ through a hybrid local-to-global representational paradigm. Specifically, in the shallow stages, the feature extraction is driven by local spatial operators (i.e., CNNs) to retain high-frequency structural semantics:
$$F_i(p) = \sigma \left( \sum_{q \in \mathcal{N}(p)} W_i \cdot F_{i-1}(q) \right)$$
where $p$ and $q$ denote spatial coordinates, and $\mathcal{N}(p)$ defines a bounded local neighborhood. While these shallow features preserve high-frequency geometric details, their receptive field $RF(F_i)$ is severely constrained ($RF(F_i) \ll H \times W$). Therefore, they capture localized distributions but lack global structural awareness. 
To break the locality constraint without incurring the high complexity of standard ViTs, the subsequent deep stages project the intermediate representations into sequences of unrolled patches and apply lightweight global self-attention mechanisms, generating a hierarchical set of deep features $\mathcal{F} = \{F_1, F_2, F_3, F_4\}$:
$$F_j = \text{Attention}(Q_j, K_j, V_j) = \text{Softmax}\left(\frac{Q_j K_j^T}{\sqrt{d_k}}\right)V_j, j \in \{1, 2, 3, 4\}$$
where the queries $Q_j$, keys $K_j$, and values $V_j$ are linear projections derived from $F_{j-1}$. This specific mathematical formulation enables long-range token-to-token interactions across the entire spatial domain. 
Unlike traditional multi-scale architectures that heavily rely on shallow representations, we exclusively utilize long-range deep features ($j \in \{1, 2, 3, 4\}$) to enhance the structural representation capacity.
As a result, it expands the receptive field to encompass the entire image space ($RF(F_j) \to H \times W$).  The deep features intrinsically encapsulate global context, serving as the basis for our subsequent design of the Deep-shifted Skip Connection (DSC) in Section \ref{sec:dsc}, motivating the selective propagation of deep representations to suppress local geometric noise. This leads to our choice of MobileViT \cite{mehta2021mobilevit} as our encoder.

\begin{figure}[t]
    \centering
    \includegraphics[width=0.8\linewidth]{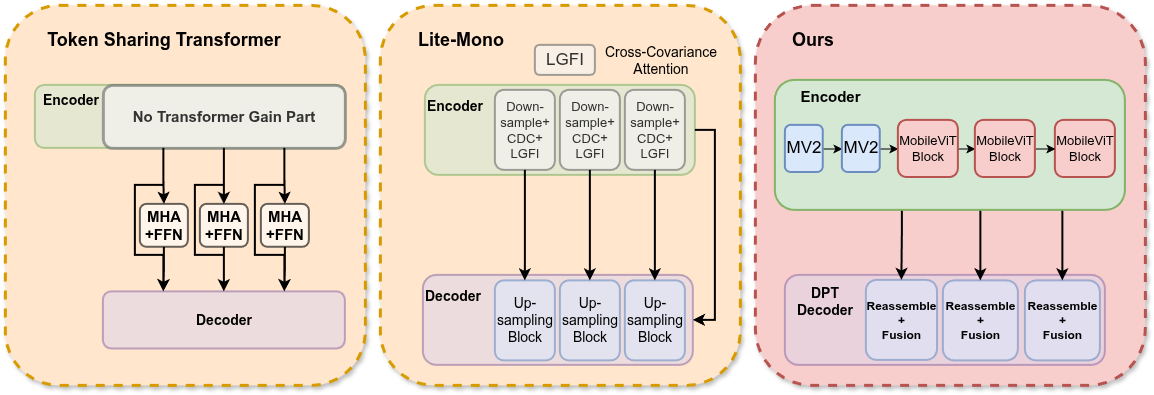}
    \caption{A representative architecture comparison of similar architectures.}
    \label{fig:archi_compare}
    \vspace{-0.5cm}
\end{figure}

As illustrated in the right panel of Figure \ref{fig:archi_compare}, compared to existing approaches,  MobileViT \cite{mehta2021mobilevit} provides a global receptive field directly at the encoder level by integrating standard ViT modules, making it inherently better suited for foundation model paradigms.
Transformer modules were frequently integrated into UNet skip connections to accelerate inference speed, with TST \cite{lee2023tst} serving as representative examples, as shown in the left panel of Figure \ref{fig:archi_compare}. 
However, incorporating Transformer modules exclusively into skip connections prevents the deeper encoder layers from benefiting from global receptive field gains. 
Compared to task-specific custom architectures like Lite-mono \cite{zhang2023litemono} (the middle panel of Figure \ref{fig:archi_compare}) and ZipDepth \cite{tosi2026zipdepth}, MobileViT \cite{mehta2021mobilevit} is inherently compatible with foundation model frameworks. Furthermore, MobileViT retains complete Vision-Transformer-based global reasoning rather than relying on attention approximations. Compared to hand-crafted lightweight backbones, MobileViT achieves superior performance across standard vision benchmarks, delivering more robust semantic representations. 
Besides, MobileViT is more compatible with transferring architectural knowledge from large-scale pretraining.

\subsubsection{Channel-Reduced DPT Decoder}

Given the limited feature capacity, a conventional large-scales decoder leads to severe overfitting and feature redundancy. Therefore, we limited decoder channel into 64, and compress the feature from skip connection to 1/8. This capacity-aware design reduces the parameter to the theoretical lower limit, filtering the noise across different layers.


\subsubsection{Deep-shifted Skip Connection} \label{sec:dsc}
Conventional encoder-decoder architectures typically aggregate multi-scale encoder features through skip connections to preserve spatial details. However, features from different stages exhibit distinct contextual information, and directly aggregating them may introduce feature misalignment and contextual discrepancies \cite{huang2021alignseg,huang2021fapn}. This issue can be more pronounced in lightweight encoders, whose limited depth and capacity provide less opportunity to contextualize local representations. Thus, densely incorporating shallow features may not necessarily benefit lightweight MDE models.

To address this issue, we introduce \textit{Deep-shifted Skip Connection}, which shifts skip connections toward deeper encoder stages. Instead of densely propagating features from early layers, we selectively connect the decoder to deeper, more contextually enriched representations. This design reduces reliance on less-contextualized shallow features while retaining effective hierarchical information for depth prediction. Since it only modifies the feature connection topology without introducing additional modules or parameters, it is particularly suitable for resource-constrained MDE.

\subsection{Hierarchy Regression Module}
We introduce a lightweight metric depth head, Hierarchy Regression (HieR) module, to achieve smaller size and better deploying performance. The HieR module is built upon three key components: Predefined Logarithmic Bin Anchors, a Simplified Adjuster, and a Coarse-to-Fine Depth Representation. Since all pixels share a common depth range, independently generating a complete set of depth bins for every pixel introduces unnecessary computational overhead and parameter increase. We therefore construct a shared set of logarithmically spaced anchors, which efficiently captures the multiplicative variation of depth across the predefined range. To retain input adaptivity, the Simplified Adjuster applies bounded, data-dependent corrections to these anchors with minimal additional computation. Based on the resulting coarse prediction, the Coarse-to-Fine Depth Representation further estimates a fine-grained residual within the corresponding depth interval, improving depth precision through additive residual refinement.

\subsubsection{Predefined Logarithmic Bin Anchors}
We generate the bins based on a prior of an exponential distribution of depth, and subsequently refine them at the data level using an adjuster module. Concretely, coarse bins are constant values and generated according to the maximum and the minimum value of a dataset, following an exponential distribution. First, the min-max depth interval is converted into logarithmic space $d_{max}^{ln} = ln(d_{max}), d_{min}^{ln} = ln(d_{min})$. The interval $[d_{min}^{ln}, d_{max}^{ln}]$ is then split  equally as follows: 
\begin{equation}
b_k^{\text{ln}} = d_{min}^{ln} + k \cdot \frac{d_{max}^{ln} - d_{min}^{ln}}{n-1}, \quad k = 0,1,\ldots,n-1 
\end{equation}
Where $n$ denotes the number of bins. Eventually, the definition of logarithmic bin anchors $B$ is:
\begin{equation}
B = [exp(b_0^\text{log}), exp(b_1^\text{log}), ... , exp(b_{n-1}^\text{log})]
\end{equation}
\subsubsection{Simplified Adjuster}
A light-weight adjuster module is designed to enable learnable data-driven strategies. The adjuster slightly changes the predefined bin anchors according to the $m$ input multi-scale feature iteratively. The adaptive average pooling flattens four multi-scale features into a 1D feature $f_l$, where $l \in \{0,1,2,3\}$. Then, a two-layer MLP block with RELU activation is used to learn the bias. The output of the MLP block is normalized and then scaled with a factor $\lambda$. In practice, we use $\lambda = 0.05$ as \cite{li2024binsformer}. The predefined bins are iteratively refined with adjuster:
\begin{equation}
\hat{B} = [\hat{b}_0, \hat{b}_1, ... , \hat{b}_{n-1} ], \hat{b}_k = \frac{\sum^{n}_{l=0} (b_k + b_k\cdot\lambda \cdot tanh(f_l))}{4}
\end{equation}
\subsubsection{Coarse-to-Fine Depth Representation}
The proposed Hierarchy Regression (HieR) incorporates an additional residual component, enabling fine-grained refinement of the final bin prediction. The overall definition of HieR is as follows:
\begin{equation}
    d^{xy} = \sum_{k=0}^{n-1} p^{xy}_k \cdot \hat{B}_k + \sum_{k=0}^{n-1} {p^{xy}}'_k \cdot R_k
\end{equation}
Here, $\sum_{k=0}^{n-1} {p^{xy}}'_k \cdot R_k$ represents the bins of the residual hierarchy, serving to refine the prediction of the last bin width. $p^{xy}$ denotes the bin probability of pixel at location $(x,y)$. Specifically, the residual hierarchy decomposes the predefined bins into each defined by its local width $\delta_k$:
\begin{equation}
    \quad \delta_k = b_{k+1} - b_k, k \in [0, 1, ..., n-2]
\end{equation}
Since this process yields a residual hierarchy with one fewer dimension than the predefined bins, we reuse the width of the last bin to fill the missing dimension and preserve structural consistency. Therefore, the final Residual hierarchy $R$ is defined as:
\begin{equation}
    \quad R = [\delta_0, \delta_1, ..., \delta_{k-1}, \delta_k] , k \in [0, 1,  ..., n-1]
\end{equation}




\section{Experiment}
\label{sec:experiment}

\subsection{Implementation Details}

We implement RePDepth in Pytorch and train on a single NVIDIA V100. During the training process, we adopt the AdamW optimizer with a learning rate of $1\times10^{-3}$ and a weight decay of $1\times10^{-5}$. The model is trained for 20 epochs with a batch size of 32 on NYUD v2 dataset. On KITTI dataset, we train 15 epochs with a batch size of 16. Both datasets are Eigen split. We adopt the widely recognized Eigen split \cite{eigen2014depth} for data partitioning across both datasets.

\subsection{In-domain Comparisons} \label{sec:in-domain comparisons}
To ensure a standardized comparison with previous methods, we follow the evaluation protocol of LMDepth \cite{long2025lmdepth} to perform in-domain comparisons on KITTI \cite{geiger2013kitti} and NYUD v2 \cite{Silberman2012nyudv2}, representing outdoor and indoor scenes, respectively. Table \ref{tab:kitti} presents a comparison between RePDepth and the existing methods on KITTI dataset with multiple metrics. We introduce two variants based on the backbone scale: RePDepth-S (MobileViT-S) and RePDepth-XXS (MobileViT-XXS). Our experiments are grouped into high- and low-resolution settings. The high-resolution setup closely mirrors the native dataset resolutions (640 $\times$ 480 for NYUD v2 and 384 $\times$ 1152 for KITTI), whereas the low-resolution variant operates at half scale. Notably, to accommodate the varying structural constraints of different network architectures, we select the resolution closest to, yet strictly not exceeding, the target input sizes to ensure a fair and competitive evaluation.

According to constraints on the input image size of MobileViT \cite{mehta2021mobilevit}, we used 256$\times$576 for small input size, and 384$\times$1152 for large input size. RePDepth-S outperforms the best existing method, LMDepth \cite{long2025lmdepth}, by 2.9\%, and only 3\% lower than existing LFMs \cite{bhat2023zoedepth, yang2024da1, yang2024da2}. Despite having only 1.85M parameters, our smallest model (RePDepth-XXS) achieves a $\delta_1$ accuracy of 94.2\%, outperforming the previous best result around 1.6\%. Table \ref{tab:nyu} shows a comparison of our method with publicly available approaches on NYUD v2 \cite{Silberman2012nyudv2}. RePDepth-S outperforms the existing methods, even when the input image size is slightly smaller.


\begin{table*}[t!]
\vspace{-0.3cm}
\centering
\caption{In-domain comparison with state-of-the-art lightweight MDE models on KITTI dataset.}
\label{tab:nyu_comparison}
\resizebox{\textwidth}{!}{
\begin{tabular}{lcccccccccc}
\hline \hline
\textbf{Method} & \textbf{Resolution} & \textbf{Arch} & \textbf{Params} & FLOPS & $\delta_1\uparrow$ & $\delta_2\uparrow$ & $\delta_3\uparrow$ & \textbf{REL}$\downarrow$ & \textbf{Sq-rel}$\downarrow$ & \textbf{RMSE}$\downarrow$ \\
\midrule
\multicolumn{11}{c}{\textbf{Low Resolution}} \\ \hline
FastDepth \cite{wofk2019fastdepth} & 192$\times$640 & CNN & 3.9M & 1.82G & 0.808 & 0.945 & 0.981 & 0.150 & 0.890 & 5.321  \\
DaNet \cite{sheng2022danet} & 192$\times$620 & ViT+CNN & 8.2M & 3.50G & 0.885 & 0.972 & 0.990 & 0.110 & 0.550 & 6.20 \\
\underline{LMDepth} \cite{long2025lmdepth} & 192$\times$620 & Mamba+CNN & 2.9M & 2.9G & \underline{0.908} & \underline{0.983} & \underline{0.996} & \underline{0.089} & \underline{0.441} & \underline{3.63} \\
\textbf{RePDepth-XXS} & 256$\times$576 & ViT+CNN & \textbf{1.85M} & 3.41G & \textbf{0.933} & \textbf{0.988} & \textbf{0.997} & \textbf{0.076} & \textbf{0.33} & \textbf{3.00} \\
\textbf{RePDepth-S} & 256$\times$576 & ViT+CNN & 5.86M & 6.27G & \textbf{0.948} & \textbf{0.991} & \textbf{0.998} & \textbf{0.068} & \textbf{0.257} & \textbf{2.76} \\
\midrule 
\multicolumn{11}{c}{\textbf{High Resolution}} \\ \hline 
FastDepth \cite{wofk2019fastdepth}  & 384$\times$1280 & CNN & 6.17M & 4.00G & 0.889 & 0.974 & 0.993 & 0.094 & 0.499 & 3.983 \\
DaNet \cite{sheng2022danet} & 384$\times$1280 & ViT+CNN & 8.2M & 7.85G & 0.920 & 0.981 & 0.995 & 0.086 & 0.411 & 3.52 \\
\underline{LMDepth} \cite{long2025lmdepth}  & 384$\times$1280 & Mamba+CNN & 2.9M & 4.05G & \underline{0.926} & \underline{0.988} & \underline{0.997} & \underline{0.079} & \underline{0.352} & \underline{3.28} \\
\textbf{RePDepth-XXS} & 384$\times$1152 & ViT+CNN &  \textbf{1.85M} & 5.85G & \textbf{0.942} & \textbf{0.991} & \textbf{0.998} & \textbf{0.070} & \textbf{0.280} & \textbf{2.76} \\
\textbf{RePDepth-S} & 384$\times$1152 & ViT+CNN & 5.86M &9.14G & \textbf{0.955} & \textbf{0.992} & \textbf{0.998} & \textbf{0.065} & \textbf{0.234} & \textbf{2.53} \\ \hline
\hline
\end{tabular}}
\label{tab:kitti}
\vspace{-0.3cm}
\end{table*}


\begin{table*}[t!]
\centering
\caption{In-domain comparison with state-of-the-art lightweight MDE models on NYUD v2 dataset.}
\resizebox{\linewidth}{!}{
\begin{tabular}{lcccccccccc}
\hline \hline
\textbf{Method} & \textbf{Resolution} & \textbf{Arch} & \textbf{Params} & FLOPS & \textbf{$\delta_1\uparrow$} & \textbf{$\delta_2\uparrow$} & \textbf{$\delta_3\uparrow$} & \textbf{REL$\downarrow$} & \textbf{log10$\downarrow$} & \textbf{RMS$\downarrow$} \\ \hline
\multicolumn{10}{c}{\textbf{Low Resolution}} \\ \hline
FastDepth \cite{wofk2019fastdepth}      & $240 \times 320$ & CNN & 3.9M & 0.75G & 0.771 & 0.939 & 0.976 & 0.135 & - & 0.580 \\
DaNet \cite{sheng2022danet}              & $228 \times 304$ & ViT+CNN & 5.60M & 1.50G & 0.829 & 0.963 & 0.991 & 0.140 & 0.059 & 0.487 \\
\underline{LMDepth} \cite{long2025lmdepth}           & $240 \times 320$ & Mamba+CNN & 2.9M & 0.72G & \underline{0.833} & \underline{0.968} & 0.993 & \underline{0.134} & \underline{0.055} & \underline{0.471} \\ 
RePDepth-XXS                           & $256 \times 384$ & ViT+CNN & 1.85M & 3.83G & 0.812 & 0.953 & 0.987 & 0.148 & 0.061 & 0.490 \\
\textbf{RePDepth-S}                    & $256 \times 384$ & ViT+CNN & 5.86M &5.94G & \textbf{0.846} & \textbf{0.970} & 0.993  & \textbf{0.128} & \textbf{0.054} & \textbf{0.439} \\
\hline\multicolumn{10}{c}{\textbf{High Resolution}} \\ \hline
FastDepth \cite{wofk2019fastdepth}       & $480 \times 640$ & CNN & 3.9M & 4.00G & 0.778 & 0.942 & 0.987 & 0.142 & - & 0.591 \\
DaNet \cite{sheng2022danet}              & $480 \times 640$ & ViT+CNN & 8.2M & 5.51G & 0.829 & 0.963 & 0.991 & 0.140 & 0.059 & 0.487 \\
\underline{LMDepth} \cite{long2025lmdepth}           & $480 \times 640$ & Mamba+CNN & 2.9M & 2.77G & \underline{0.854} & \textbf{0.977} & \underline{0.995} & \underline{0.123} & \underline{0.052} & \underline{0.438} \\ 

RePDepth-XXS                           & $448 \times 576$ & ViT+CNN & \textbf{1.85M} & 5.09G & 0.827 & 0.963 & 0.991 & 0.137 & 0.058 & 0.468 \\
\textbf{RePDepth-S}                    & $448 \times 576$ & ViT+CNN & 5.86M &8.24G & \textbf{0.858} & \underline{0.974} & \underline{0.994}  & \textbf{0.121} & \textbf{0.051} & \textbf{0.420} \\
\hline \hline
\end{tabular}%
}
\label{tab:nyu}
\vspace{-0.3cm}
\end{table*}

\begin{figure}[h!]
    \centering
    \textbf{NYU Depth V2} \\
    \setlength{\tabcolsep}{1pt}
    \renewcommand{\arraystretch}{0.8}
    \begin{tabular}{ccccc}
        \subfloat{\includegraphics[width=0.19\textwidth,height=0.13\textwidth]{fig/comparison/guidedepth_nyu/image_604.png}} &
        \subfloat{\includegraphics[width=0.19\textwidth,height=0.13\textwidth]{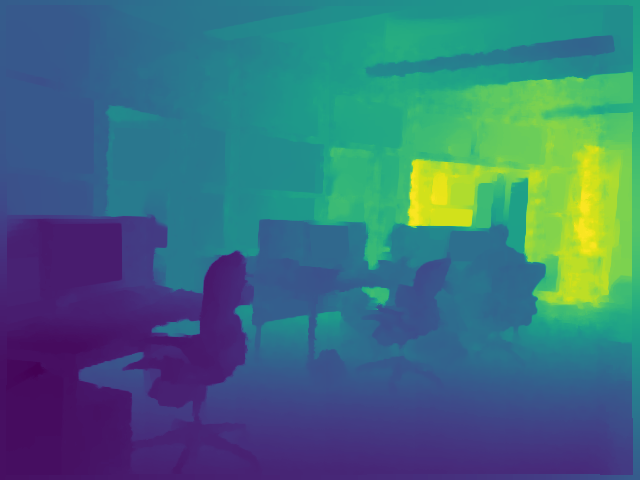}} &
        \subfloat{\includegraphics[width=0.19\textwidth,height=0.13\textwidth]{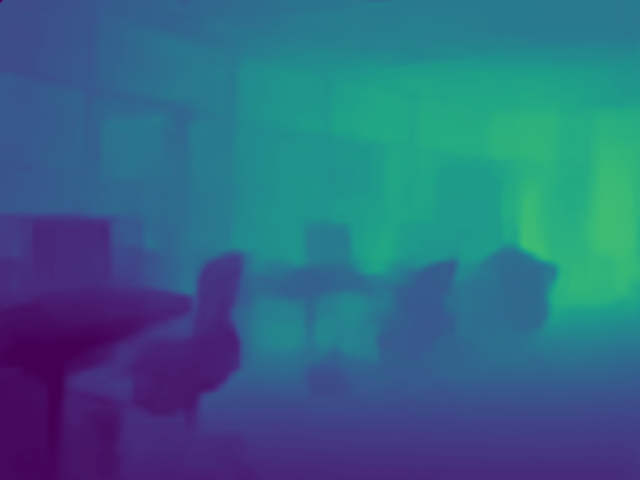}} &
        \subfloat{\includegraphics[width=0.19\textwidth,height=0.13\textwidth]{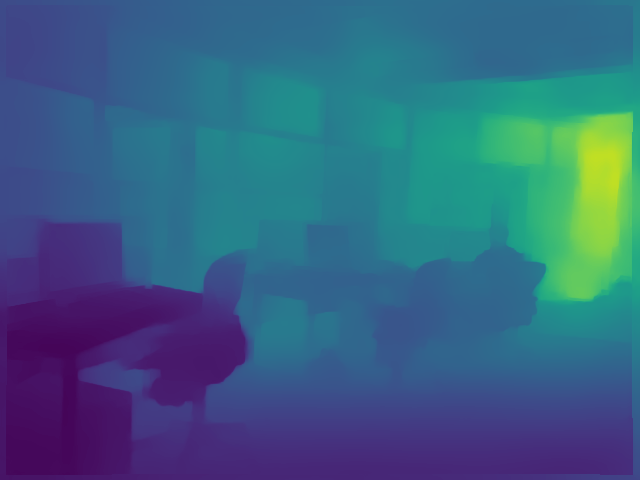}} &
        \subfloat{\includegraphics[width=0.19\textwidth,height=0.13\textwidth]{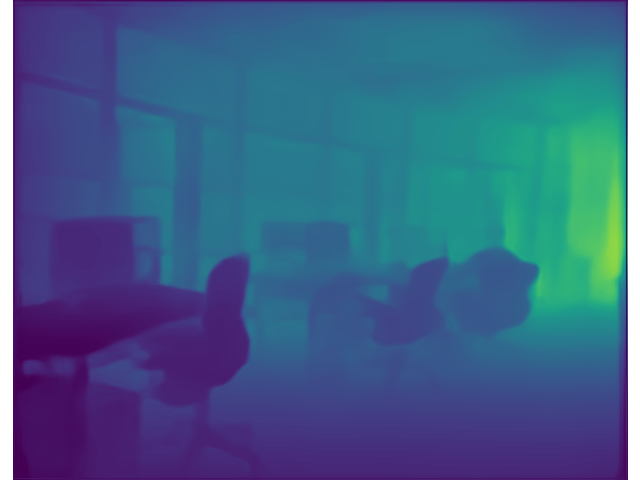}} \\[-10pt] \rotatebox[origin=l]{90}{Zoom In}
        \subfloat{\includegraphics[width=0.10\textwidth,height=0.10\textwidth, trim=80 150 200 30, clip]{fig/comparison/guidedepth_nyu/image_604.png}} &
        \subfloat{\includegraphics[width=0.10\textwidth,height=0.10\textwidth, trim=80 150 200 30, clip]{fig/comparison/guidedepth_nyu/gt_604.png}} &
        \subfloat{\includegraphics[width=0.10\textwidth,height=0.10\textwidth, trim=80 150 200 30, clip]{fig/comparison/guidedepth_nyu/danet_106_pred.png}} &
        \subfloat{\includegraphics[width=0.10\textwidth,height=0.10\textwidth, trim=80 150 200 30, clip]{fig/comparison/guidedepth_nyu/gd.png}} &
        \subfloat{\includegraphics[width=0.10\textwidth,height=0.10\textwidth, trim=80 150 200 30, clip]{fig/comparison/guidedepth_nyu/hrd_603.png}} \\[-8pt]
        
        \subfloat{\includegraphics[width=0.19\textwidth,height=0.13\textwidth]{fig/comparison/guidedepth_nyu/image_103}} &
        \subfloat{\includegraphics[width=0.19\textwidth,height=0.13\textwidth]{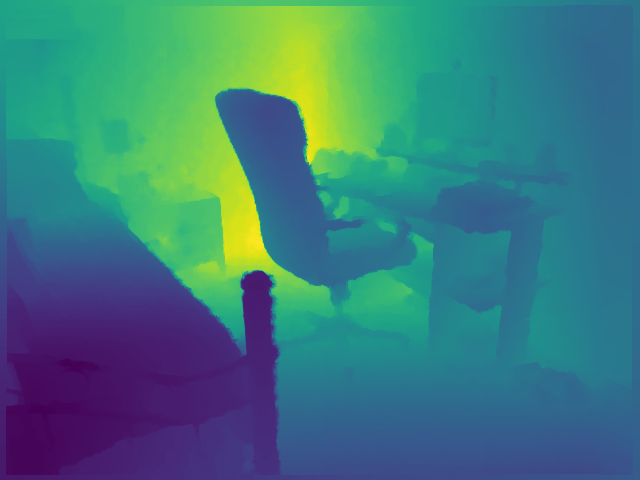}} &
        \subfloat{\includegraphics[width=0.19\textwidth,height=0.13\textwidth]{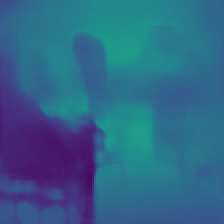}} &
        \subfloat{\includegraphics[width=0.19\textwidth,height=0.13\textwidth]{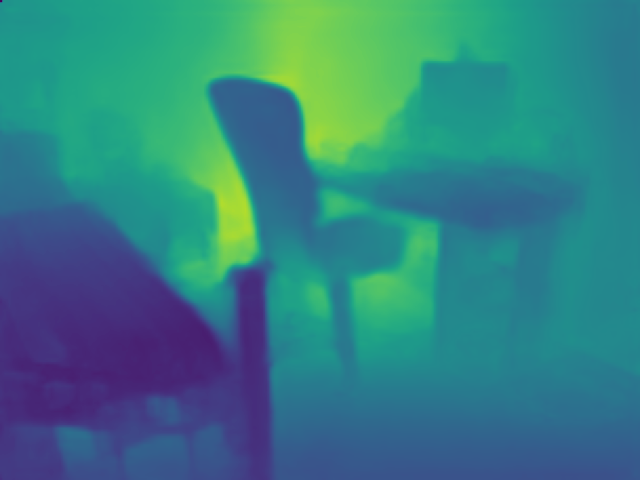}} &
        \subfloat{\includegraphics[width=0.19\textwidth,height=0.13\textwidth]{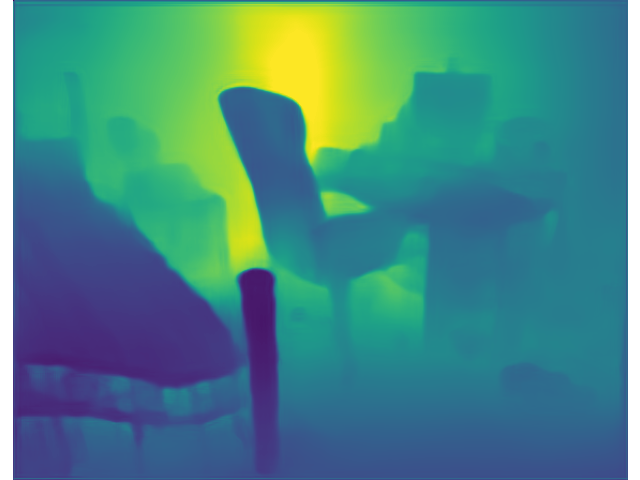}} \\[-10pt] \rotatebox[origin=l]{90}{Zoom In}
        \subfloat{\includegraphics[width=0.10\textwidth,height=0.10\textwidth, trim=30 180 290 60, clip]{fig/comparison/guidedepth_nyu/image_103}} &
        \subfloat{\includegraphics[width=0.10\textwidth,height=0.10\textwidth, trim=30 180 290 60, clip]{fig/comparison/guidedepth_nyu/gt_103.png}} &
        \subfloat{\includegraphics[width=0.10\textwidth,height=0.10\textwidth, trim=15  90 145 30, clip]{fig/comparison/fastdepth_nyu/398_gt.png}} &
        \subfloat{\includegraphics[width=0.10\textwidth,height=0.10\textwidth, trim=30 180 290 60, clip]{fig/comparison/danet_nyu/398_pred.png}} &
        \subfloat{\includegraphics[width=0.10\textwidth,height=0.10\textwidth, trim=30 180 290 60, clip]{fig/comparison/hierdepth_nyu/131_pred.png}} \\  

    \end{tabular} \\ [5pt]
    \textbf{KITTI} \\
    \begin{tabular}{ccccc}
        \subfloat{\includegraphics[width=0.19\textwidth,height=0.09\textwidth,trim={0pt 0pt 0pt 0pt},clip]{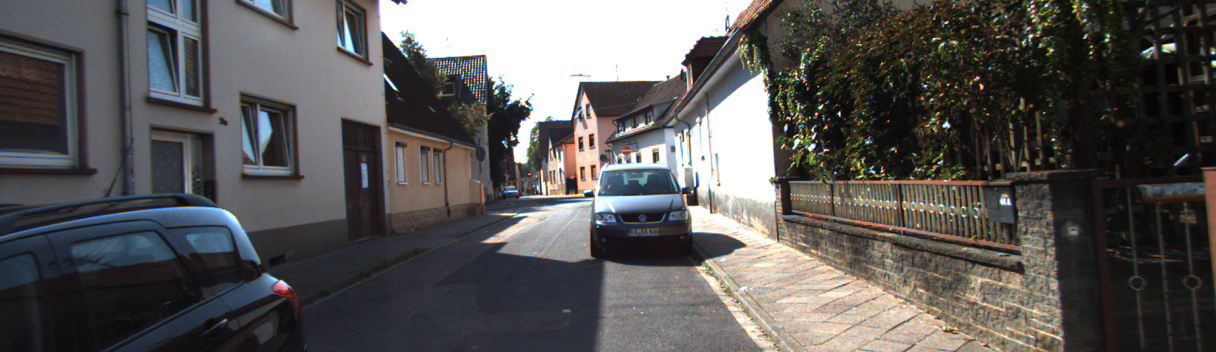}} &
        \subfloat{\includegraphics[width=0.19\textwidth,height=0.09\textwidth,trim={0pt 120pt 0pt 120pt},clip]{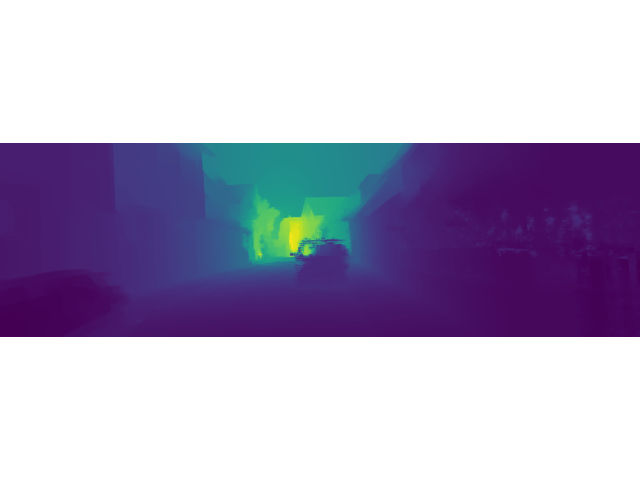}} &
        \subfloat{\includegraphics[width=0.19\textwidth,height=0.09\textwidth,trim={0pt 120pt 0pt 120pt},clip]{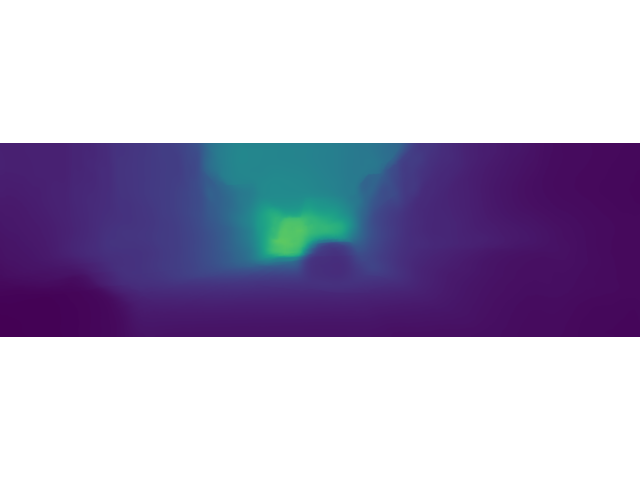}} &
        \subfloat{\includegraphics[width=0.19\textwidth,height=0.09\textwidth,trim={0pt 0pt 0pt 0pt},clip]{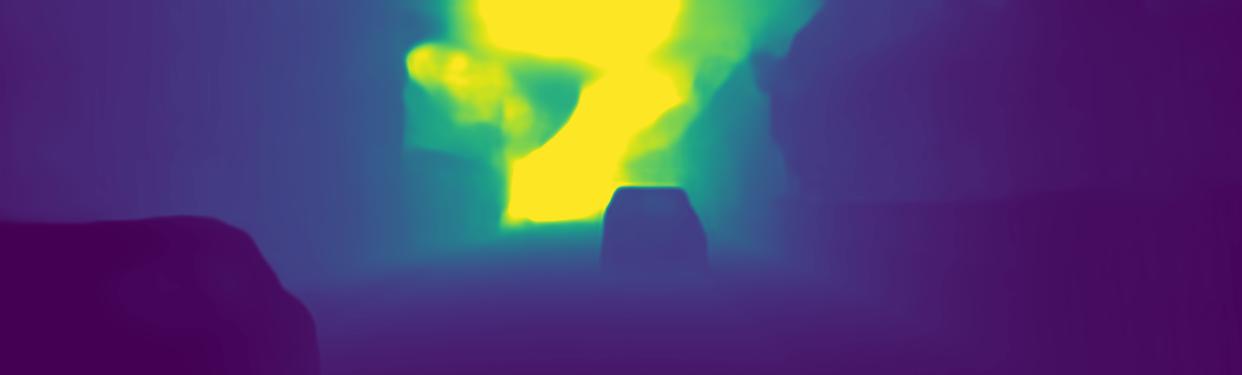}} &
        \subfloat{\includegraphics[width=0.19\textwidth,height=0.09\textwidth,trim={0pt 0pt 0pt 0pt},clip]{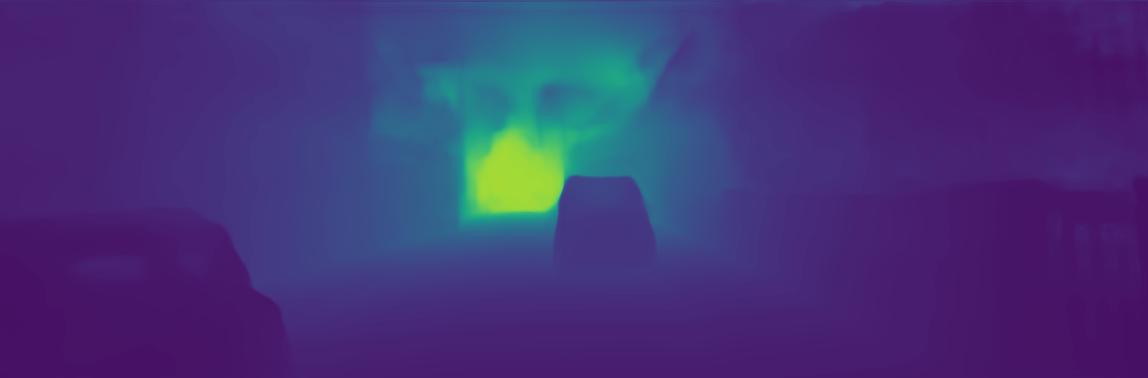}} \\[-10pt] \rotatebox[origin=l]{90}{Zoom In}
        \subfloat{\includegraphics[width=0.10\textwidth,height=0.10\textwidth,trim=1000 0 0 150,clip]{fig/comparison/hierdepth_kitti/201_img.png}} &
        \subfloat{\includegraphics[width=0.10\textwidth,height=0.10\textwidth,trim=0 0 0 0,clip]{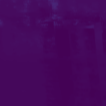}} &
        \subfloat{\includegraphics[width=0.10\textwidth,height=0.10\textwidth,trim=0 0 0 0,clip]{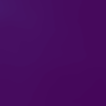}} &
        \subfloat{\includegraphics[width=0.10\textwidth,height=0.10\textwidth,trim=1000 0 0 150,clip]{fig/comparison/litemono_kitti/201_disp.jpeg}} &
        \subfloat{\includegraphics[width=0.10\textwidth,height=0.10\textwidth,trim=1000 0 0 160,clip]{fig/comparison/hierdepth_kitti/201_pred.png}} \\[-8pt]

        \subfloat{\includegraphics[width=0.19\textwidth,height=0.09\textwidth,trim={0pt 0pt 0pt 0pt},clip]{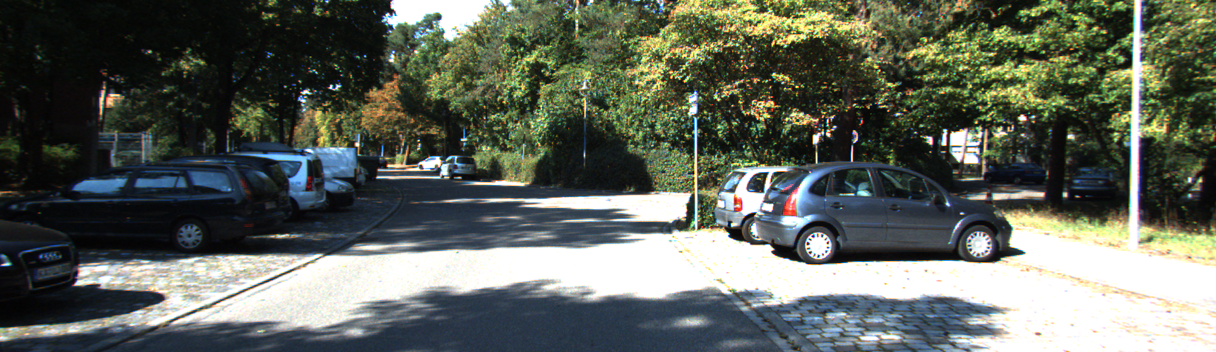}} &
        \subfloat{\includegraphics[width=0.19\textwidth,height=0.09\textwidth,trim={0pt 110pt 0pt 110pt},clip]{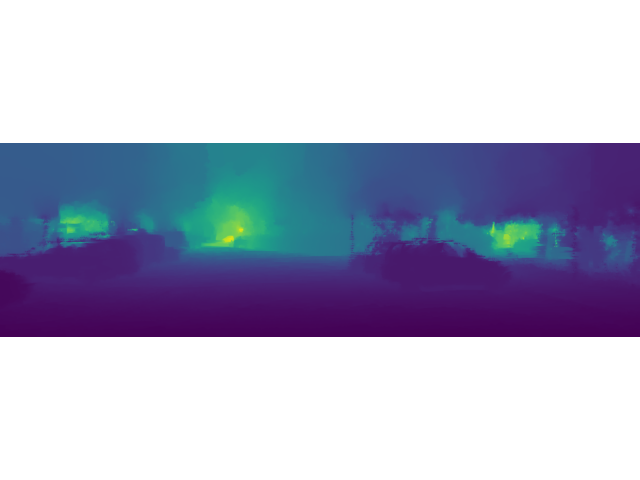}} &
        \subfloat{\includegraphics[width=0.19\textwidth,height=0.09\textwidth,trim={0pt 110pt 0pt 110pt},clip]{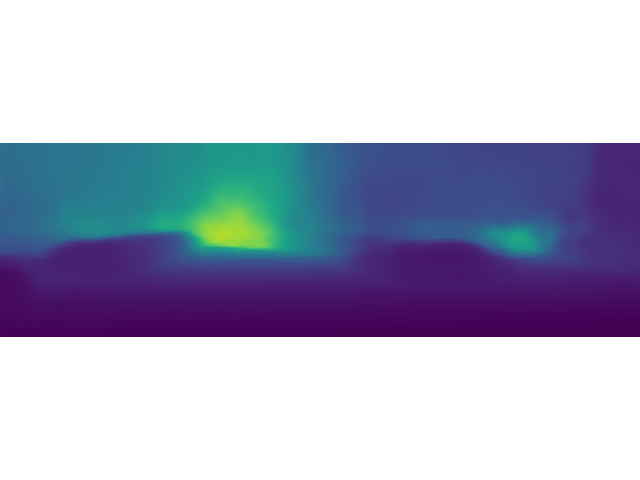}} &
        \subfloat{\includegraphics[width=0.19\textwidth,height=0.09\textwidth,trim={0pt 0pt 0pt 0pt},clip]{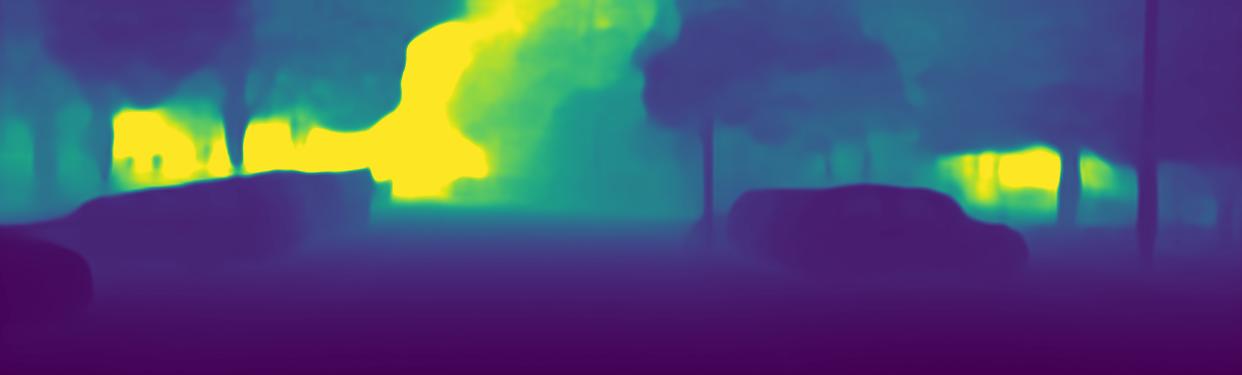}} &
        \subfloat{\includegraphics[width=0.19\textwidth,height=0.09\textwidth,trim={0pt 0pt 0pt 0pt},clip]{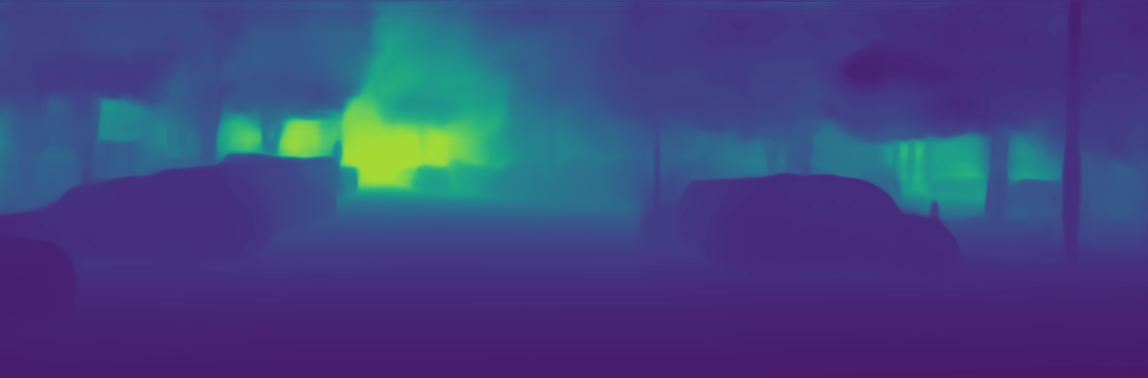}} \\[-10pt] \rotatebox[origin=l]{90}{Zoom In}
        \subfloat{\includegraphics[width=0.10\textwidth,height=0.10\textwidth,trim=920 100 200 85 ,clip]{fig/comparison/hierdepth_kitti/104_img.png}} &
        \subfloat{\includegraphics[width=0.10\textwidth,height=0.10\textwidth,trim=325 140 85 145 ,clip]{fig/comparison/guidedepth_kitti/gt_101.png}} &
        \subfloat{\includegraphics[width=0.10\textwidth,height=0.10\textwidth,trim=325 140 85 145 ,clip]{fig/comparison/guidedepth_kitti/depth_101.png}} &
        \subfloat{\includegraphics[width=0.10\textwidth,height=0.10\textwidth,trim=920 100 200 100,clip]{fig/comparison/litemono_kitti/104_disp.jpeg}} &
        \subfloat{\includegraphics[width=0.10\textwidth,height=0.10\textwidth,trim=850 107 180  93,clip]{fig/comparison/hierdepth_kitti/104_pred.png}} \\[-8pt]

        \\[-2pt]
    \end{tabular}

    \caption{
        Qualitative comparison of depth estimation results on NYUD v2 and KITTI scenarios. Overall, Our method demonstrates superior detail preservation.
    }
    \label{fig:qualitative_comparison}
\end{figure}

\subsection{Qualitative Comparison}

The qualitative results are presented in Figure. \ref{fig:qualitative_comparison}. As observed, our model achieves superior detail reconstruction across both indoor and outdoor scenes. 

Concretely, in indoor environments, fine structures are restored with significantly higher fidelity to the ground truth. As shown in the zoom in view of NYUD V2 results, our model demonstrates exceptional performance in capturing fine-grained structural details, faithfully preserving complex geometries such as door frames, bedside lamps, bookcase frameworks, and individual books on shelves. Notably, our model yields superior reconstruction quality on thinner structures, ranging from bedside lamps to bookcase frames and shelved books.

In outdoor settings, our method demonstrates better boundary recovery for distant objects as well as challenging small structures. Furthermore, our model exhibits superior detail preservation across diverse scenarios, yielding sharp depth predictions for near-range railings, distant traffic cones, trees, streetlights poles, and traffic signal poles. Crucially, our model successfully captures the subtle depth structure of the traffic cones (including the trees in the background), whereas all competing approaches fail to beware the existence of this object.

\subsection{Ablation Studies}
In our ablation studies, we aim to answer the following questions to validate our design choices: 1. Is our method compared well with naively compressing the foundation model. 2. How does the MobileViT backbone perform compared to other mainstream lightweight architectures? 3. Can deeper connections achieve better feature representations than conventional multi-scale fusions? 4. What is the contribution of the proposed HieR module to the overall performance?

\subsubsection{Comparison Among Encoders and Different Decoder Settings.} 
Table \ref{tab:encoder_ablation} compares lightweight encoders (MobileNets \cite{sandler2018mobilenetv2, howard2019searching} and MobileViT \cite{mehta2021mobilevit}) within our encoder-DPT decoder framework. For a fair evaluation, we fix the DPT decoder at 64 channels with a 1/8 skip-connection compression ratio across all models, yielding varying total sizes. Input resolutions are set to 448$\times$576 for MobileViT and 480$\times$640 for MobileNets. Results show that MobileViT-S achieves the best metrics, while the ultra-lightweight MobileViT-XXS outperforms several significantly larger counterparts. Although increasing decoder channels predictably improves accuracy at the expense of model size, subsequent parameter-matched experiments confirm that these performance gains stem from architectural superiority rather than mere capacity differences.


\begin{table*}[t!]
\centering
\caption{The ablation study on the impact of different decoders on NYUD v2 dataset with a fixed input resolution of 448$\times$576. Chn Number denotes the channel number of decoder.  }
\resizebox{\linewidth}{!}{
    \begin{tabular}{l|c|c|cccccc}
    \hline \hline
    \textbf{Encoder} & \textbf{Chn Number} & \textbf{Total Size} & \textbf{$\delta_1 \uparrow$} & \textbf{$\delta_2 \uparrow$} & \textbf{$\delta_3 \uparrow$} & \textbf{REL $\downarrow$} & \textbf{log10 $\downarrow$} & \textbf{RMS $\downarrow$} \\ \hline 
    MobileVit XXS \cite{mehta2021mobilevit}     & 64 & 1.85M & 0.827 & 0.962 & 0.989 & 0.138 & 0.0587 & 0.469    \\
    Mobilenet V2 \cite{sandler2018mobilenetv2}  & 48 & 2.76M & 0.812 & 0.968 & 0.993 & 0.136 & 0.0594 & 0.470    \\
    Mobilenet V2                                & 64 & 3.49M & 0.840 & 0.970 & 0.994 & 0.127& 0.0551 & 0.445    \\ 
    Mobilenet V3 \cite{howard2019searching}     & 48 & 3.24M & 0.825 & 0.966 & 0.992 & 0.136& 0.0579 & 0.458    \\ 
    Mobilenet V3                                & 64 & 4.00M & 0.831 & 0.969 & 0.994 & 0.135& 0.0568 & 0.454    \\
    MobileViT S                                 & 48 & 5.61M & 0.842 & 0.969 & 0.992 & 0.129 & 0.0548 & 0.443   \\ 
    MobileViT S                                 & 64 & 5.86M & \textbf{0.858} & \textbf{0.972} & \textbf{0.993} & \textbf{0.121}& \textbf{0.0515} & \textbf{0.421}    \\ 

    \hline \hline
    \end{tabular}%
}
\label{tab:encoder_ablation}
\vspace{-0.5cm}
\end{table*}


\begin{table*}[h!]
\centering
\caption{The results of the ablation study on each proposed components on NYUD v2. The input size was set to $448 \times 576$. }
\vspace{-0.3cm}
\resizebox{\linewidth}{!}{
\begin{tabular}{c|c|c|cc cc cc}
\hline \hline
Method &Bin (coarse/fine)  & \textbf{Params} & \textbf{$\delta_1 \uparrow$} & \textbf{$\delta_2 \uparrow$} & \textbf{$\delta_3 \uparrow$} & \textbf{REL $\downarrow$} & \textbf{log10 $\downarrow$} & \textbf{RMS $\downarrow$} \\ \hline
HieR (- fine bins )           &64/-     & 5.86M & \textbf{0.8601}& 0.969 & 0.993  & 0.1227& 0.0521  & 0.4238    \\
HieR  &64/16    & 5.86M & 0.8578 & \textbf{0.972} & \textbf{0.993} & \textbf{0.1214}& \textbf{0.0514} & \textbf{0.4208}    \\  
HieR  &32/8     & 5.86M & 0.8503         & 0.970 & 0.993  & 0.1251& 0.0533  & 0.4330   \\ 
HieR  &128/32   & 5.88M& 0.8524         & 0.973 & 0.993  & 0.1235& 0.0530  & 0.4281   \\ 
HieR  &64/64    & 5.86M& 0.8541         & 0.971 & 0.993  & 0.1258& 0.0533  & 0.4363   \\
ZoeDepth head\cite{bhat2023zoedepth,yang2024da1}&64/-     & 5.98M& 0.8462         & 0.971 & 0.993  & 0.1275& 0.0542  & 0.4348   \\ 
\hline \hline
\end{tabular}%
}
\label{tab:components_ablation}
\vspace{-0.3cm}
\end{table*}


\begin{table}[h!]
\centering
    \caption{Performance comparison of feature connection strategies across various lightweight encoders and existing methods in the literature. `DSC' denotes Deep-shifted Skip Connection, whereas `MSC' represents conventional Multi-scale Skip Connection. }
    \resizebox{0.8\linewidth}{!}{
    \begin{tabular}{lcccccc}
    \hline \hline
    Encoder/Model & Con Type & Size &FLOPS & Layers & $\mathbf{\delta_1}\uparrow$  & Abs~Rel$\downarrow$  \\ \hline
    \multicolumn{6}{c}{\textbf{Indoor(NYU)}} \\ \hline
    MobileNet v2 & MSC    & 5.36M &8.38G & [1 , 3 , 11, 18] & 0.803 & 0.145 \\ 
    MobileNet v2 & DSC    & 5.74M &3.51G & [11, 15, 17, 18] & \textbf{0.812} & \textbf{0.141} \\ \hline
    MobileNet v3 & MSC    & 5.24M &4.00G & [3 , 6 , 12, 16] & 0.840 & 0.130 \\ 
    MobileNet v3 & DSC    & 6.83M &2.75G & [10, 12, 15, 16] & \textbf{0.844} & \textbf{0.128} \\ \hline
    MobileViT S  & MSC    & 5.73M &9.78G & [4 , 6 , 8 , 11] & 0.825 & 0.137 \\
    MobileViT S  & DSC    & 5.86M  &8.24G & [8 , 9 , 10, 11] & \textbf{0.858 (3.3\%$\uparrow$) } & \textbf{0.121 (11.6\%$\downarrow$)} \\ \hline
    GuideDepth \cite{rudolph2022guidedepth}  & MSC    & 5.8M &17.45G & [0 , 0 , 0, 0] & 0.840 & 0.128 \\
    GuideDepth   & DSC    & 6.0M &19.25G & [11, 18, 20, 23] & 0.847 & 0.126\\ \hline

    \multicolumn{6}{c}{\textbf{Outdoor(KITTI)}}\\ \hline
    MobileNet v2 & MSC   & 5.36M &14.18G& [1 , 3 , 11, 18] & 0.948 & 0.067 \\ 
    MobileNet v2 & DSC   & 5.74M &3.23G & [11, 15, 17, 18] & \textbf{0.959} & \textbf{0.066} \\ \hline
    MobileNet v3 & MSC   & 5.24M &6.79G & [3 , 6 , 12, 16] & 0.948 & 0.068 \\ 
    MobileNet v3 & DSC   & 6.83M &4.76G & [10, 12, 15, 16] & 0.947 & \textbf{0.066} \\ \hline
    MobileViT S  & MSC   & 5.73M &16.66G & [4 , 6 , 8 , 11] & 0.944 & 0.071 \\ 
    MobileViT S  & DSC   & 5.86M  &9.14G & [8 , 9 , 10, 11] & \textbf{0.955 (1.1\%$\uparrow$)} & \textbf{0.065 (8.4\%$\downarrow$)} \\ \hline
    Lite-Mono \cite{zhang2023litemono}    & MSC  & 8.76M  &11.21G & [ 8, 13, 24] & 0.904 & 0.097 \\ 
    Lite-Mono                              & DSC  & 9.15M  &12.09G & [13, 23, 24] & \textbf{0.911 (0.6\%$\uparrow$)} & \textbf{0.093(4.1\%$\downarrow$)} \\ \hline
    \hline
    \end{tabular}
    }
    \label{tab:dsc}
\vspace{-0.5cm}
\end{table}

\subsubsection{Deep Connections VS Multi-scale Feature}
We investigate the impact of the skip connections (between encoder and decoder) on model performance and size within our model. Since skip connections at different locations vary in channel dimensions, they further introduce discrepancies in overall model size. To address this, we adjust the channel compression ratios (1/2, 1/4, 1/8) following the skip connections to keep the parameter scales closely aligned. As shown in Table \ref{tab:dsc}, the deep skip connections generally outperform multi-scale skip connections across different encoders across different architectures (encoder-DPT decoders \cite{yang2024da1,yang2024da2}, Lite-Mono\cite{zhang2023litemono}, and GuideDepth \cite{rudolph2022guidedepth}). This discrepancy is more evident in MobileNetV2 for indoor scenes and in MobileViT across both indoor and outdoor scenes. Early MobileViT stages (1–2) consist of local CNN convolutions lacking global attention, meaning MSC inevitably injects high-frequency noise into the decoder. In contrast, deeper stages (3–4) incorporate ViT-based global context, allowing the removal of shallow connections to deliver cleaner, semantically purified guidance.

\subsubsection{HieR Module} 
We further verified the effectiveness of the HieR module, shown in Table \ref{tab:components_ablation}. All hyperparameters were unchanged. The model with an appropriately configured HieR module reaches a superior performance.
$\delta_1$ can be marginally improved without finer bins. However, this comes at the cost of worse performance across all other metrics. The results also show that the design with 64 coarse bins with 16 hierarchy residual achieved highest performance. Moreover, the HieR module contains fewer parameters than the corresponding module in LocalBins \cite{bhat2022localbins} (approximately 0.04M vs. 0.16M). Our design shows superior results compared to the ZoeDepth head (also used in Depth Anything v1/v2) counterpart.

\begin{table}[t!]
\centering
    \begin{minipage}[t]{0.48\textwidth}
        \captionof{figure}{The data manipulation pipeline used for Indoor \& Outdoor Performance Gap investigation.}
        \centering
        \resizebox{!}{0.4\linewidth}{
            \input{fig/augmentation.tex}
        }
        \label{fig:aug}
        \vspace{-0.3cm}
        \captionof{table}{Diagnostic analysis of spatial context \textbf{on indoor/outdoor dataset}.}
        \resizebox{\linewidth}{!}{
        \begin{tabular}{ll|cc|ll|cc}
        \toprule
        \multicolumn{4}{c|}{KITTI} & \multicolumn{4}{c}{NYUD v2}\\ \hline
        Region & Strategy & $\delta_1 \uparrow$  & $Abs Rel \downarrow$ & Region & Strategy & $\delta_1 \uparrow$ & $Abs Rel \downarrow$ \\
        \midrule
        Left  & Origin  & 0.919 & 0.083 & Left & Origin  & 0.790 & 0.151    \\
        Left  & Stretch & 0.810 & 0.119 & Left & Stretch & 0.361 & 0.304   \\
        \midrule
        Upper & Origin  & 0.425 & 0.311 & Upper & Origin & 0.577 & 0.231  \\
        Lower & Origin  & 0.312 & 0.313 & Lower & Origin & 0.550 & 0.297  \\
        Upper & Stretch & 0.020 & 0.691 & Upper & Stretch& 0.111 & 0.418  \\
        Lower & Stretch & 0.683 & 0.159 & Lower & Stretch& 0.302 & 0.297  \\
        Swap  & Up/Down & 0.110 & 0.375 & Swap  &Up/Down & 0.491 & 0.232  \\
        \bottomrule
        \end{tabular}
        }
        \label{tab:cuts_sourcedomain}
        \vspace{-0.3cm}
    \end{minipage}\hfill 
    \begin{minipage}[t]{0.5\textwidth}
        \vspace{0pt}
        \centering
        \captionof{table}{Comparison between straightforward scaling and the proposed lightweight design.}
        \label{tab:compression_comparison}
        \resizebox{\linewidth}{!}{
        \begin{tabular}{lccc}
        \toprule
        \textbf{Architecture} &
        \textbf{Depth Head} &
        \textbf{$\delta_1$ $\uparrow$ (KITTI/NYU)} &
        \textbf{Abs Rel $\downarrow$ (KITTI/NYU)} \\
        \midrule
        Downsized DAv1
        & HieR
        & 0.750 / 0.644
        & 0.177 / 0.250 \\
        
        RePDepth
        & HieR
        & \textbf{0.955 / 0.858}
        & \textbf{0.065 / 0.121} \\
        \bottomrule
        \end{tabular}}

        \vspace{0pt}
        \captionof{table}{Efficiency and computational complexity comparison on NVIDIA Jetson Orin Nano. All models are tested at an input resolution of $384 \times 384$ under 25w power mode.}
        \resizebox{\linewidth}{!}{
        \begin{tabular}{lccccc}
        \hline \hline
        Model & Framework & Accuracy & VRAM  & FPS  \\ \hline
        Lite-Mono    & TensorRT& FP16  & -     & 58  \\
        RT-MonoDepth & TensorRT& FP16  & -     & 63  \\
        ZipDepth     & Pytorch & FP16  & -     & 66  \\
        Depth Anything v2 small   & Pytorch & FP32  & - & 5  \\
        Depth Anything v2 small   & TensorRT& FP16  & - & 77  \\
        RePDepth-S   & Pytorch & FP32  & 880MB & 22  \\
        RePDepth-S   & TensorRT& FP16  & 273MB & 66  \\
        RePDepth-XXS & Pytorch & FP32  & 434MB & 36  \\
        RePDepth-XXS & TensorRT& FP16  & 269MB & 96  \\ \hline
        \hline 
        Module & Framework & Size  & Delay & Speed up \\ 
        \hline
        ZoeDepth head   & Pytorch & 0.16M & 12.77ms & 1$\times$\\
        HieR module     & Pytorch & 0.04M & 3.72ms & 3.43$\times$\\ \hline
        \hline
        \end{tabular}
        }
        \vfill
        \vspace{-0.5cm}
        \label{tab:spd_test}
    
    \end{minipage}
\vspace{-0.3cm}
\end{table}

\subsubsection{Beyond straightforward scaling} 
To evaluate whether straightforward scaling can substitute a dedicated lightweight design, we baseline against a downsized Depth Anything V1 \cite{yang2024da1}. By restricting both decoders to 64 channels, we align their parameter budgets (ours: 5.86M vs. Downsized DAv1: 5.78M) by reducing the embedding dimension from 384 to 256, the depth from 12 to 6, and the number of heads from 6 to 4.
\textbf{The results in Table \ref{tab:compression_comparison} correspond to relative improvements of 27.3\%/33.2\% in $\delta_1$ and relative reductions of 63.3\%/51.6\% in Abs Rel.} Comparing Table \ref{tab:compression_comparison} with the last row of Table \ref{tab:components_ablation}, our MobileViT-DPT framework achieves 84.6\% $\delta_{1}$ using the same DAv1 (ZoeDepth) head and decoder, significantly outperforming naively compressed DAv1. By eliminating head dependencies, using the same decoder, this result confirms the intrinsic superiority of our proposed architecture.


\subsection{Indoor \& Outdoor Performance Gap} \label{sec:spatial}

We observe a constant performance gap between indoor and outdoor scenarios. As shown in Tables \ref{tab:kitti} and \ref{tab:nyu}, existing methods (including ours) generally achieve superior quantitative performance in outdoor scenarios compared to indoor environments. We attribute this performance discrepancy primarily to the domain-inherent characteristics of the respective datasets. Accordingly, we focus our empirical validation of this dataset-driven phenomenon specifically within our proposed framework. To verify this hypothesis, we manipulated the Field of View (FoV) through cropping to observe our model's behavior under context-shifting crops, as shown in Figure \ref{fig:aug}. Furthermore, we applied aspect ratio stretching to the input images to investigate whether the model possesses robustness against geometric shape distortions.

In Table \ref{tab:cuts_sourcedomain}, the results show that our model experienced a significant performance loss when the upper part of the inputs is stretched to the original size. Swapping the upper and lower parts of the input also leads to a performance degradation. This is consistent with Dijk's \cite{dijk2019neural} conclusion that certain MDE models rely on the vertical image position of obstacles but not on their apparent
size. Our experiments further examine whether this observation holds in indoor environments (NYUD v2), revealing a similar directional trend, even with less severe degradation. However, it is worth noting that the performance degradation on NYUD v2 is less pronounced than on KITTI. We hypothesize that this difference stems from the greater diversity in camera poses present in NYUD V2. Nevertheless, such pose variations are insufficient for the model to withstand more severe FOV truncation.

To verify whether the spatial cropping sensitivity observed in Section \ref{sec:spatial} is specific to our architecture, we extend the partial cropping evaluation (e.g., retaining only the left, top, or bottom half of the input image) to a representative foundation model, Depth Anything V1 \cite{yang2024da1}. The results are shown in Table \ref{tab:cuts_indoor} and \ref{tab:cuts_outdoor}. 
Overall, the results reveal that both lightweight and large foundation models suffer performance degradation under half-cropping evaluations. 
However, the extent of this drop varies substantially across cropping configurations, exhibiting a remarkably consistent trend across model scales. 
Most notably, across both indoor and outdoor scenes, retaining the upper half of the input image and stretching it back to original resolution (\textit{Upper, Stretch}) incurs the most severe performance collapse. While outdoor models are primarily governed by a global vertical gradient, indoor models exhibit a significantly higher sensitivity to the input aspect ratio.
This demonstrates that the indoor-outdoor performance gap primarily stems from dataset-inherent biases, rather than the model architecture or its capacity.

\begin{table}[h!]
\centering
\caption{Diagnostic analysis of spatial context \textbf{on the KITTI dataset}. The deeper shades of gray represent the magnitude of the negative performance impact.}
\label{tab:cuts_outdoor}
\small
\resizebox{\textwidth}{!}{
\begin{tabular}{llcccc|llcccc}
\toprule
\multicolumn{6}{c|}{RePDepth-S} & \multicolumn{6}{c}{Depth Anything V1}\\ \hline
Region & Strategy & $\delta_1 \uparrow$ & $\delta_2 \uparrow$ & $\delta_3 \uparrow$ & $Abs Rel \downarrow$ & Region & Strategy & $\delta_1 \uparrow$ & $\delta_2 \uparrow$ & $\delta_3 \uparrow$ & $Abs Rel \downarrow$ \\
\midrule
Left  & Origin & 0.919 & 0.987 & 0.997 & 0.083 & Left & Origin & 0.978 & 0.997 & 1.0   & 0.053       \\
Left  & Stretch & 0.810 & 0.943 & 0.983 & 0.119 & Left & Stretch& 0.969 & 0.997 & 1.0   & 0.066      \\
\midrule
Upper & Origin & 0.425 & 0.716 & 0.884 & 0.311 & Upper & Origin & 0.507 & 0.854 & 0.979 & 0.221  \\
Lower & Origin & 0.312 & 0.955 & 0.995 & 0.313 & Lower & Origin & 0.356 & 0.995 & 1.000 & 0.279  \\
\textbf{Upper} & \textbf{Stretch}& \textbf{0.020} & \textbf{0.059} & \textbf{0.124} & \textbf{0.691} & \textbf{Upper} & \textbf{Stretch}& \textbf{0.040} & \textbf{0.146} & \textbf{0.397} & \textbf{0.496}  \\
Lower & Stretch & 0.683 & 0.960 & 0.996 & 0.159& Lower & Stretch& 0.926 & 0.999 & 1.000 & 0.118 \\

\bottomrule
\end{tabular}
}
\vspace{-0.3cm}
\end{table}

\begin{table}[h!]
\centering
\caption{Diagnostic analysis of spatial context \textbf{on the NYUD v2dataset}. The deeper shades of gray represent the magnitude of the negative performance impact. The data shows the stretched inputs exhibit a worse performance.}
\label{tab:cuts_indoor}
\small
\resizebox{\textwidth}{!}{
\begin{tabular}{llcccc|llcccc}
\toprule
\multicolumn{6}{c|}{RePDepth-S} & \multicolumn{6}{c}{Depth Anything V1}\\ \hline
Region & Strategy & $\delta_1 \uparrow$ & $\delta_2 \uparrow$ & $\delta_3 \uparrow$ & $Abs Rel \downarrow$ & Region & Strategy & $\delta_1 \uparrow$ & $\delta_2 \uparrow$ & $\delta_3 \uparrow$ & $Abs Rel \downarrow$ \\
\midrule
Left & Origin     & 0.790 & 0.969 & 0.988 & 0.151 & Left & Origin     & 0.965 & 0.997 & 0.999  & 0.070\\
Left & Stretch          & 0.361 & 0.676 & 0.872 & 0.304 & Left & Stretch          & 0.885 & 0.990 & 0.998 & 0.100\\
\midrule
Upper & Origin   & 0.577 & 0.876 & 0.970 & 0.231 & Upper & Origin    & 0.572 & 0.929 & 0.988 & 0.191\\
Lower & Origin    & 0.550 & 0.848 & 0.957 & 0.297 & Lower & Origin    & 0.870 & 0.992 & 0.999 & 0.115\\
Upper & \textbf{Stretch }        & \textbf{0.111} & \textbf{0.329 }& \textbf{0.642} & \textbf{0.418} & \textbf{Upper} & \textbf{Stretch}         & \textbf{0.080} & \textbf{0.490} & \textbf{0.943} & \textbf{0.353}\\
Lower & \textbf{Stretch}         & \textbf{0.302} & \textbf{0.665} & \textbf{0.903} & \textbf{0.297} & \textbf{Lower} & \textbf{Stretch}         & \textbf{0.268} & \textbf{0.893} & \textbf{0.997} & \textbf{0.251}\\
\bottomrule
\end{tabular}
}
\vspace{-0.5cm}
\end{table}

\vspace{-0.3cm}
\subsection{Zero-Shot Experiments}
We investigate the zero-shot metric depth generalization of the proposed model on unseen indoor/outdoor datasets, as shown in Table \ref{tab:zero_shot_results}. iBims-1 \cite{ibims}, SUN RGB-D \cite{song2015sun}, and DIODE indoor \cite{diode_dataset} datasets were used for zero-shot testing of indoor scenes.
Similarly, the outdoor dataset is trained and fine-tuned on the KITTI dataset. \cite{geiger2013kitti}. VKITTI2 \cite{cabon2020vkitti2}, and DIODE outdoor \cite{diode_dataset} are selected as the zero-shot test protocol. All models are trained on NYUD v2 and KITTI, and directly tested on unseen datasets without any fine-tuning. Generally, RePDepth performs slightly lower than larger models. However, RePDepth consistently retains a considerable portion of the generalizability observed in large models across both indoor and outdoor settings. 
The results indicate that carefully designed lightweight networks have stronger generalizability, instead of larger model capacity.


\vspace{-0.3cm}
\subsection{Edge Deployment} 
We investigated the deployment performance of our model and other counterparts, shown in Table \ref{tab:spd_test}. The inference speed of RePDepth-XXS achieves 96FPS under TensorRT and FP16 settings. The lightest VRAM consumption of our models remains as little as 269 MB. Furthermore, the lower part of Table \ref{tab:spd_test} shows proposed lightweight HieR module is 3.43 times faster than ZoeDepth head \cite{bhat2023zoedepth,yang2024da1, yang2024da2}. These results demonstrate that our model achieves competitive real-time inference speeds and high memory efficiency compared to CNN-based approaches, which naturally hold an edge in inference speed.

\begin{table*}[h!]
\centering
\caption{Zero-shot metric depth comparison on multiple datasets.}
\vspace{-0.3cm}
\begin{tabular}{cc cc cc cc}
\hline \hline
\multicolumn{8}{c}{Indoor Datasets}
\\ \midrule
\multirow{2}{*}{Method} & \multirow{2}{*}{Size} & \multicolumn{2}{c}{SUN RGB-D \cite{song2015sun}} & \multicolumn{2}{c}{iBims-1 \cite{ibims}}  & \multicolumn{2}{c}{DIODE Indoor \cite{diode_dataset}} \\
\cmidrule(lr){3-4} \cmidrule(lr){5-6} \cmidrule(lr){7-8} 
& & AbsRel~($\downarrow$) & $\delta_1$~($\uparrow$) & AbsRel & $\delta_1$ & AbsRel & $\delta_1$  \\ \midrule

RePDepth-XXS         & 1.85M  & 0.793    & 0.218 & 0.269 & 0.583  & \textbf{0.382} & \textbf{0.400}  \\
RePDepth-S           & 5.86M  & 0.815   & 0.18   & \textbf{0.242} & \textbf{0.622}  & 0.397 & 0.388  \\
GuideDepth \cite{rudolph2022guidedepth}   & 5.8M     & \textbf{0.391} & \textbf{0.350} & 0.766   & 0.274  & 0.580 & 0.294    \\
DANet \cite{sheng2022danet}               & 8.2M     & 0.651 & 0.133 & 0.457   & 0.474  & 0.390 & 0.291    \\
\hline

DAv1 \cite{yang2024da1}          & 355M     & 0.500 & 0.660 & 0.150 & 0.714 & - & -  \\
ZoeDepth \cite{bhat2023zoedepth} & 345M     & 0.520 & 0.545 & 0.169 & 0.656 & - & -  \\ \hline 

\multicolumn{8}{c}{Outdoor Datasets}
\\ \hline
\multirow{2}{*}{Method} & \multirow{2}{*}{Size} & \multicolumn{3}{c}{VKITTI v2 \cite{cabon2020vkitti2}}  & \multicolumn{3}{c}{DIODE Outdoor \cite{diode_dataset}} \\
\cmidrule(lr){3-5} \cmidrule(lr){6-8} 
& & AbsRel~($\downarrow$) & & $\delta_1$~($\uparrow$) & AbsRel  & & $\delta_1$ \\ \midrule

RePDepth-XXS     & 1.85M  & 0.172 && 0.694  & 0.679 && 0.194  \\
RePDepth-S       & 5.86M  & \textbf{0.160} && 0.737  & 0.714 && 0.204   \\
GuideDepth \cite{rudolph2022guidedepth}   & 5.8M      & 0.360 && 0.377  & 0.827 && 0.186   \\
\hline

DAv1 \cite{yang2024da1}                  & 355M     & 0.085 && 0.913     & 0.794 && 0.288  \\
ZoeDepth \cite{bhat2023zoedepth}         & 345M     & 0.106 && 0.844     & 0.814 && 0.237  \\ \hline \hline

\end{tabular}
\label{tab:zero_shot_results}
\vspace{-0.3cm}
\end{table*}


\section{Conclusions}
\label{sec:conclusions}

In this study, we propose a lightweight monocular depth estimation model, RePDepth, following an encoder-DPT decoder architecture which utilizes a mobile ViT encoder, deep-shifted skip connections (DSC) and a novel Hierarchy Regression (HieR) module to better preserve global representation in lightweight MDE. Extensive evaluations demonstrate that RePDepth outperforms existing lightweight MDE models across indoor and outdoor benchmarks, while enabling real-time edge deployment and robust zero-shot generalization. Beyond raw performance, our work highlights the necessity of encoder-level ViT paradigms, refined skip-connection topologies, and effective depth representations, while offering critical insights into how dataset camera view bias affects cross-scene robustness. Moving forward, future research will prioritize advancing the zero-shot generalization of metric depth across unconstrained, real-world scenes, while exploring next-generation representation-preserving paradigms to further close the performance gap between compact models and heavy foundation architectures.


\subsubsection*{LLM / AI Usage Disclosure}
In this work, we used generative AI tools for refining text readability and recommending relative references. We have not used generative AI tools for tasks with required disclosure, such as synthetic data generation, theoretical modeling, or method implementation. We have reviewed all AI-assisted work. We take responsibility for the final content of this work, including text, claims or artifacts produced with the aid of generative AI.

\subsubsection*{Acknowledgments}
The author(s) wish to acknowledge the Centre for eResearch at the University of Auckland and the Nectar Research Cloud for providing high-performance virtual machine resources to support this research. We also acknowledge the use of the eResearch Infrastructure Platform hosted by the Crown company, Research and Education Advanced Network New Zealand (REANNZ) Ltd., and funded by the Ministry of Business, Innovation \& Employment. URL: https://www.reannz.co.nz

\bibliographystyle{unsrtnat}
\bibliography{references}  

\appendix
\section{Appendix}

\end{document}